%% file: main.tex
\documentclass[a4paper,twoside]{article}

\usepackage{epsfig}
\usepackage{subcaption}
\usepackage{calc}
\usepackage{amssymb}
\usepackage{amstext}
\usepackage{amsmath}
\usepackage{amsthm}
\usepackage{multicol}
\usepackage{pslatex}
\usepackage{apalike}
\usepackage{algorithm2e}
\usepackage[bottom]{footmisc}
\usepackage{graphicx}
\usepackage{booktabs}
\usepackage{tikz}
\usepackage[hyphens]{url}
\usepackage{SCITEPRESS}%

\begin{document}

\title{Does Calibration Data Matter for Static Key-Channel Selection in Mixed-Precision KV Cache Quantization?}

\author{\authorname{Yusuf Talha \c{C}etinkaya and Ayse Yilmazer-Metin}
\affiliation{Department of Computer Engineering, Istanbul Technical University, Istanbul, T\"urkiye}
\email{\{cetinkayay17, yilmazerayse\}@itu.edu.tr}}


\abstract{Large language models store the keys and values of past tokens in a KV cache, which can be compressed to 2 bits per stored number.
Mixed-precision methods keep a few key channels at 4 bits, and an offline method chooses these channels once, from a calibration text.
We ask whether this text must match the text the model will later process, and if not, why.
We calibrate three small instruction-tuned models on web text, code, mathematics, dialogue and random tokens.
Compared with calibration on web text, 5--13\% of the 4-bit channels change when we calibrate on another domain, and 22--26\% when we calibrate on random tokens.
Perplexity rarely changes.
At the largest budget, calibrating on the domain used for testing gives perplexity within $\pm0.5\%$ of calibrating on web text for 8 of 9 model--domain combinations.
This robustness does not mean that any channels would work, because random channels increase perplexity by 2.7--12.5\% and lower accuracy by 3.9--14.2 points in a passkey test.
Channel-swap experiments suggest that high-ranked channels selected by every calibration text carry much of the benefit.
On two 7--8B models, in-domain calibration was again rarely needed, but random-token calibration failed on one of them.}

\onecolumn \maketitle \normalsize \setcounter{footnote}{0} \vfill

\section{\uppercase{Introduction}}
\noindent When a language model generates text, it keeps the attention keys and values of all previous tokens in a key--value (KV) cache.
For long inputs this cache can take more memory than the model weights, so it is often quantized, that is, stored with fewer bits.
At 2 bits, however, the model's predictions become noticeably worse~\cite{kivi}.
Several methods therefore keep a small set of sensitive key channels at 4 bits~\cite{mixkvq,kitty,chanmix}. We call this set of channels a \emph{channel mask}.
Some methods choose these channels again for every input~\cite{mixkvq,kitty}.
Others choose them once, offline, from a calibration text~\cite{chanmix}.
An offline choice requires no online channel scoring, but it depends on the calibration text.

This raises a practical question.
Should a model that will process code be calibrated on code?
For the compression of model weights, the choice of calibration data is known to matter in some settings~\cite{williams2024impact,bandari2024c4}.
For the choice of key channels, it has hardly been studied, and only between two general-purpose text corpora~\cite{cetinkaya2027oarskv}.

We study this question for one static selection rule and three small models, and check the main result on two larger models.
We propose no new selection method. Our prior work~\cite{cetinkaya2027oarskv} proposed a static selection method and found that its channel ranking transfers between C4 and WikiText-2. Here we ask how far this robustness extends, to large domain shifts and random tokens, why it holds and where it fails.
We calibrate on web text, code, mathematics, dialogue and random tokens and test on held-out code, mathematics and dialogue. We find:
\begin{itemize}
\item The calibration text changes which channels are selected but rarely changes perplexity. On the small models, even random tokens give good selections.
\item The choice of channels still matters. Random channels increase perplexity by 2.7--12.5\%. Channel-swap experiments suggest that a shared set of high-ranked \emph{core channels}, selected by every calibration text, contributes to this robustness.
\item We add two harder tests in which the model must use information from far back in the context. When the context contains an exact copy of the text being predicted, random channels become 1.4 to 8 times as harmful as on natural text, while the perplexity gap between in-domain and web-text calibration grows for only one of nine model--domain pairs. A passkey test gives further evidence based on accuracy, although its small differences depend on how the answers are scored.
\item On Llama-3.1-8B and Qwen2.5-7B, in-domain calibration is again rarely needed. Random-token calibration, however, is clearly worse than web text on Qwen2.5-7B, so random tokens are not a reliable substitute for natural calibration text.
\end{itemize}

\section{\uppercase{Background}}
\begin{figure*}[!t]
\centering
\resizebox{0.85\textwidth}{!}{\input{figures/schema.tex}}
\caption{(a) A calibration text is passed through the model with a quantized KV cache, every key channel receives a score, and the $K$ channels with the highest scores are stored at 4 bits. These channels form the channel mask. The number of 4-bit channels in a layer is its per-layer budget. (b) Calibrating on eight calibration sets (four domains, two samples each) gives eight channel masks. Channels selected in all eight are the core channels. The remaining channels of the C4 mask are the edge channels.}
\label{fig:schema}
\end{figure*}
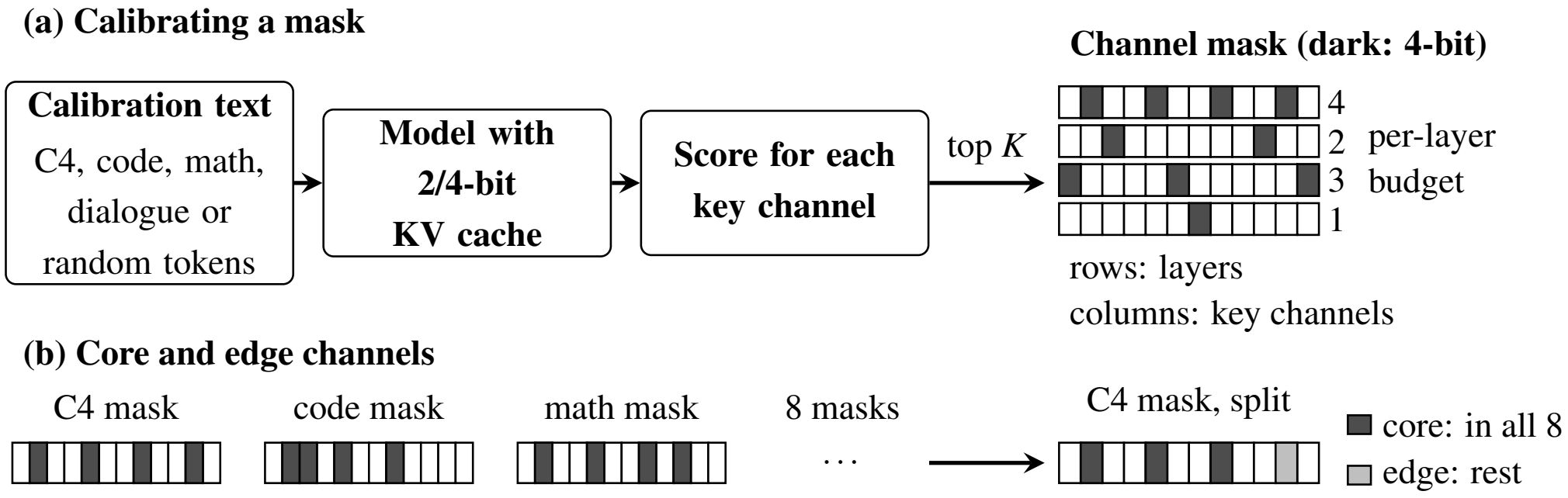

\subsection{Quantizing the KV Cache}
\noindent Each attention head stores one key vector and one value vector per token. The entries of these vectors are called channels.
KIVI~\cite{kivi} quantizes keys per channel and values per token, and keeps the most recent tokens in full precision (FP16).
In its 2-bit setting, KIVI stores both keys and values with 2 bits. We call this setting K2V2.

\subsection{Channel Masks}
\noindent A mixed-precision method stores a small set of sensitive key channels at 4 bits instead of 2.
We call this set of channels the \emph{channel mask} (Figure~\ref{fig:schema}a), not to be confused with an attention mask. We use \emph{mask} and \emph{channel mask} interchangeably, and \emph{mask} always refers to a channel mask.
All other key channels and all values stay at 2 bits.
The total number of 4-bit channels is fixed. We call the number that a layer receives its \emph{per-layer budget}.
To build a channel mask, each channel receives a score, and the channels with the highest scores are selected.
An \emph{online} method recomputes the scores for every input.
A \emph{static} (offline) method computes them once, on a \emph{calibration text}, and then uses the same channel mask for every input.

\subsection{Measures}
\noindent \emph{Perplexity} measures how well the model predicts each next token of a text. Lower is better, and FP16 is the reference.
The \emph{passkey test}~\cite{landmark} hides a sentence such as ``The pass key is 48213. Remember it.'' inside a long text and asks for the number at the end. Accuracy is the share of texts for which the model returns the correct number.

\section{\uppercase{Experimental Setup}}
\noindent Our experiments vary only the calibration text, while the quantizer, the selection score and the number of 4-bit channels stay fixed.
We compare each resulting channel mask with a mask calibrated on web text by their shared 4-bit channels, by perplexity and by passkey accuracy, and use a mask with random channels to show the cost of a poor choice.

\subsection{Quantization}
\noindent Keys are quantized per channel in groups of 32 tokens and values per token.
The most recent tokens stay in FP16 until a block of 128 tokens is complete. The block is then quantized as a whole.
Keys are quantized after the rotary position embedding (RoPE)~\cite{rope}.
We simulate quantization in a single forward pass. A token sees an earlier block in quantized form once that block is complete, so errors propagate through the layers as in generation.

\begin{figure*}[!t]
\centering
\includegraphics[width=0.85\textwidth]{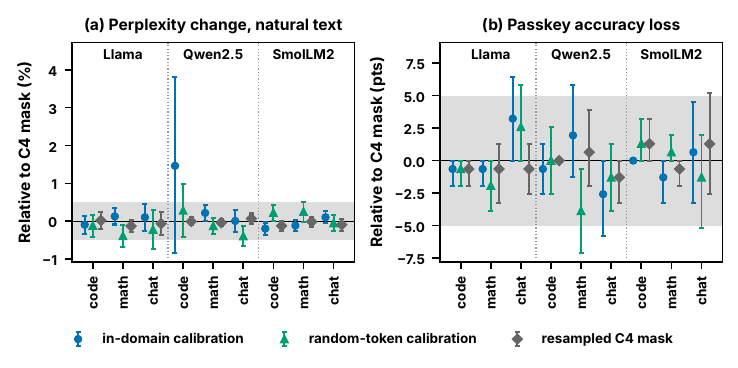}
\caption{Effect of the calibration text, relative to the C4 mask, at the largest budget. Zero means as good as the C4 mask, and higher is worse. Bars are 95\% confidence intervals. The wide interval for Qwen on code comes from one test segment. (a) Perplexity change on natural text, with a grey band at $\pm0.5\%$. (b) Loss of passkey accuracy (Section~\ref{sec:stress}), with a grey band at $\pm5$ points.}
\label{fig:calib}
\end{figure*}

\subsection{Channel Selection}
\noindent The channel mask contains $K = L\,H_{kv}\,B$ key channels, where $L$ is the number of layers, $H_{kv}$ the number of KV heads and $B$ the average number of 4-bit channels per head.
We use $B/D \in \{1/32, 2/32, 3/32\}$ of the head dimension $D$. Our main results use the largest budget, $B/D=3/32$.
Across the three budgets, this corresponds to 2.06--2.19 bits per key element, without the scales, zero points and FP16 tokens.
Each key channel $c$ of KV head $h$ in layer $l$ gets the MixKVQ score~\cite{mixkvq}, averaged over the $J$ complete 128-token blocks of the calibration text:
\begin{equation}
s_{l,h,c}=\frac{1}{J}\sum_{j=1}^{J}\Big(\frac{1}{4}\sum_{g\in j}\big[\max_{t\in g}k^{l,h}_{t,c}-\min_{t\in g}k^{l,h}_{t,c}\big]\Big)\,\overline{|q^{l,h}_{c}|}_j ,
\end{equation}
where $k^{l,h}_{t,c}$ is the key of token $t$ in channel $c$, $g$ runs over the four 32-token groups of block $j$ and $\overline{|q^{l,h}_{c}|}_j$ is the mean absolute query value in channel $c$ over block $j$ and the query heads that share KV head $h$.
The score follows MixKVQ, but the selection step does not. MixKVQ assigns three precision levels with thresholds. We use two levels, 2 and 4 bits, and a fixed number of 4-bit channels, so that all masks we compare have the same size.
We record the scores during a forward pass over the calibration text with a quantized KV cache. In this pass, online MixKVQ already stores the highest-scoring channels of each block at 4 bits, with the same number in every layer.
We then select the $K$ channels with the highest $s_{l,h,c}$ in the whole model.
The same score therefore decides both the per-layer budgets and which channels each layer selects.

\subsection{Models and Calibration Data}
\noindent We use the instruction-tuned versions of Llama-3.2-1B~\cite{llama3}, Qwen2.5-1.5B~\cite{qwen25} and SmolLM2-1.7B~\cite{smollm2}.
We calibrate on four domains: web text from C4~\cite{c4}, Python code~\cite{codeparrot}, mathematical web text~\cite{openwebmath} and dialogue~\cite{ultrachat}, the latter in each model's chat template.
From each calibration domain we take two non-overlapping \emph{samples} of 31--32 segments of 2048 tokens.
We also calibrate on \emph{random tokens}. These are segments of tokens drawn uniformly at random from the model's vocabulary, which form no meaningful text (three random seeds).
The mask calibrated on the first C4 sample, the \emph{C4 mask}, is our reference.
C4 is widely used for calibrating compressed language models~\cite{bandari2024c4}. Our prior work on static channel selection also used it~\cite{cetinkaya2027oarskv}. As broad web text, it targets none of our test domains and thus represents the choice made without knowledge of the target domain.
To see how much results change from resampling alone, we also calibrate on the second C4 sample. We call this mask the \emph{resampled C4 mask}.

\subsection{Test Data}
\noindent We test on code, mathematics and dialogue, using documents that are not part of any calibration sample.
Calibrating on the same domain as the test text is called \emph{in-domain} calibration.
C4 and random tokens are used only for calibration. On C4, in-domain and C4 calibration would coincide.
Three models and three test domains give nine \emph{model--domain pairs}.
For each pair we use 31 test segments of 2048 tokens. The first 128 tokens of a segment serve as context, and perplexity is computed on the remaining 1920 tokens.
Without 4-bit channels, K2V2 raises perplexity over FP16 on these test domains by 6--27\% for Llama and by 18--25\% for Qwen.

\begin{figure*}[!t]
\centering
\includegraphics[width=0.85\textwidth]{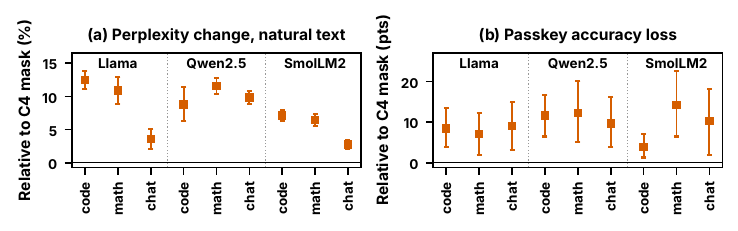}
\caption{Cost of the random-channel control relative to the C4 mask, at the largest budget, with 95\% confidence intervals. (a) Perplexity change on natural text. (b) Loss of passkey accuracy.}
\label{fig:random}
\end{figure*}

\subsection{Random-Channel Control}
\noindent To judge how large a difference is, we also build a \emph{random-channel control}. This mask has the per-layer budgets of the C4 mask but random channels within each layer. If calibration did not matter because the choice of channels did not matter, this mask would be as good as the C4 mask.

\subsection{Statistics}
\noindent We compare masks on the same test segments. For perplexity comparisons, all tests use the mean negative log-likelihood (NLL) per segment, and we report effects as relative changes in perplexity.
We call two masks equivalent if the 90\% confidence interval of their NLL difference lies within $\pm0.005$, using two one-sided tests~\cite{tost}. This margin corresponds to about $\pm0.5\%$ perplexity.
Other differences are tested with paired $t$-tests and the Holm correction~\cite{holm} over the nine pairs.
We fixed the main hypotheses and decision thresholds before the experiments. Section~\ref{sec:swap} reports one extension that we decided on after a first result.

\section{\uppercase{Calibration Changes Masks More Than Performance}}
\label{sec:masks}
\begin{figure*}[!t]
\centering
\includegraphics[width=0.85\textwidth]{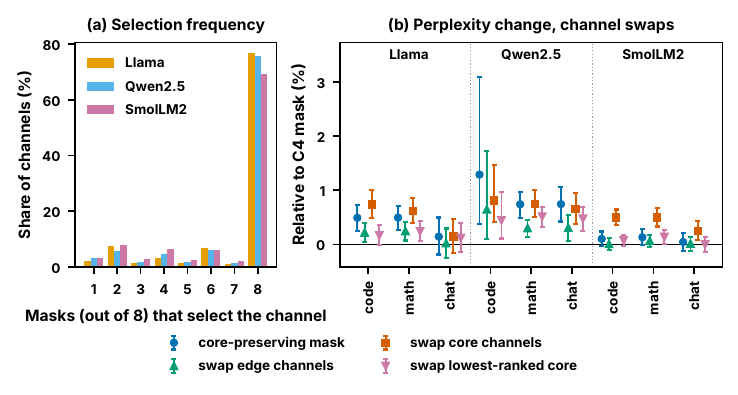}
\caption{(a) For every channel selected by at least one of the eight real-text masks (largest budget), the x-axis counts how many of the eight select it. Most are chosen by all eight and are the core channels. (b) Perplexity change relative to the C4 mask in four channel-swap experiments, averaged over 10 random draws (95\% intervals over segments and draws).}
\label{fig:core}
\end{figure*}

\subsection{Masks}
\noindent The mask changes with the calibration text.
As a baseline, two samples of the same domain select 97--99\% of the same 4-bit channels.
The C4 mask and a mask calibrated on code select only 88--92\% of the same channels, 92--95\% for mathematics and 94--95\% for dialogue.
For random tokens, the overlap with the C4 mask is 74--78\%.
The rough shape of the per-layer budgets is shared. Every calibration text gives the first layer of Qwen 76--88 channels, against 24 for an equal split.

\subsection{Perplexity}
\noindent These changes in the mask rarely change perplexity (Figure~\ref{fig:calib}a).
In-domain calibration is equivalent to C4 calibration, that is, within $\pm0.5\%$ perplexity with 90\% confidence, for 8 of 9 pairs at the largest budget, and for 7 and 6 of 9 at the smallest and the middle budget.
Equivalence thus holds less often with fewer 4-bit channels. At the smallest budget, the core channels of Section~\ref{sec:core} make up only 73--83\% of the C4 mask, against 83--87\% at the largest, so the calibration text decides a larger share of the mask.
Where equivalence fails, C4 is the better calibration text in four of six cases.
The largest difference is 1.5\% for Qwen on code. It comes from a single test segment with long, nearly repeated blocks of plotting code, which we keep in all results.
Calibration on random tokens is equivalent to C4 calibration in 17 of 27 cases (nine pairs, three seeds).
Its differences are small, at most 0.4\% at the largest budget, and their sign depends on the model.

\subsection{Channel Choice Matters}
\noindent The random-channel control increases perplexity by 2.7--12.5\% for all nine pairs (Figure~\ref{fig:random}a). These costs are much larger than the differences between calibration texts in Figure~\ref{fig:calib}.
The static C4 mask is within 0.65\% of an online variant that selects channels anew for every block with the same score. This variant uses the same two precision levels and the same total number of 4-bit channels, but selects them across the whole model for every block. It is not the original three-level MixKVQ.
Which channels are kept at 4 bits therefore matters. The calibration text changes some of these channels, yet it barely changes perplexity. The next section examines why.

\section{\uppercase{A Shared Core of High-Ranked Channels}}
\label{sec:core}

\subsection{Core and Edge Channels}
\noindent We build channel masks from eight real-text calibrations, that is, four domains with two samples each.
For each channel we count how many of the eight masks select it (Figure~\ref{fig:core}a).
Most channels are selected either by all eight masks or by only a few.
We call the channels selected by all eight the \emph{core channels}, since every calibration text selects them. The remaining channels of the C4 mask are the \emph{edge channels} (Figure~\ref{fig:schema}b).
The core channels make up 83--87\% of the C4 mask.
Masks calibrated on random tokens contain 80--84\% of the core channels but only about a third of the other selected channels.
The edge channels have the lowest scores in the C4 mask.
Core channels are stable across calibration texts by definition. Their definition uses no test data, however, so whether they carry the benefit of the mask is an empirical question, which the following experiments test.

\subsection{Channel-Swap Experiments}
\label{sec:swap}
\noindent To test the role of core and edge channels, we replace some channels of the C4 mask with random channels of the same layer and measure the change in perplexity.
The per-layer budgets stay the same, and every experiment is repeated with 10 random draws (Figure~\ref{fig:core}b).
Keeping only the core channels and filling the rest of each layer's budget with random channels increases perplexity by at most 1.3\%. Such a \emph{core-preserving mask} keeps 85--99\% of the advantage of the C4 mask over random channels.
Swapping half of the edge channels increases it by at most 0.6\%.
An initial analysis with three random draws found swapping the same number of core channels more harmful in five of nine pairs, below our planned threshold of six. We then extended the experiment to ten draws, including the original three. With ten draws, swapping core channels is more harmful for 7 of 9 pairs, and with the seven new draws alone for 8 of 9. Because the extension includes the first draws, we treat it as a follow-up, not as an independent confirmation.
We also swapped the core channels with the lowest scores. In 8 of 9 pairs, we found no clear evidence that this was more harmful than swapping edge channels.
Figure~\ref{fig:core}b shows these results for each model--domain pair.
The score rank, rather than core membership as such, thus appears to be the relevant factor. Core channels matter because most of them rank high.
On the three small models, these results suggest that much of the benefit of the mask comes from high-ranked channels shared across calibration texts.
The calibration text mainly affects channels near the selection threshold, whose replacement generally costs less.

We also tested a mask that needs no calibration data. It ranks the key channels by the norm of the corresponding row of the key projection. This mask found only 1--17\% of the core channels and increased perplexity by 2.5--12.4\% relative to the C4 mask, almost as much as random channels. This weight-norm rule therefore cannot replace calibration. It does not show that channel importance is unrelated to the weights, because the size of a key channel also depends on the input of the layer.

\section{\uppercase{Harder Tests: Repeated Context and Passkey Retrieval}}
\label{sec:stress}
\begin{table*}[!t]
\caption{Exact repetition (B+B) compared with the natural text (A+B), scored on the same tokens B. The first column shows the lower perplexity of the C4 mask under repetition. The other columns give perplexity differences relative to the C4 mask in \%, averaged over test segments. The random-channel column is a signed mean, which is positive here. The last two columns average the absolute per-segment differences, because their sign varies between segments and would otherwise cancel. In most rows, in-domain calibration stays about as close to the C4 mask as the resampled C4 mask. The Qwen code value for A+B comes mostly from one segment.}
\label{tab:repeat}
\centering
\footnotesize
\setlength{\tabcolsep}{3pt}
\begin{tabular}{llcccc}
\toprule
 & & C4 mask & Random-channel & In-domain & Resampled \\
 & & perplexity & control (\%) & calibration (\%) & C4 mask (\%) \\
Model & Domain & A+B $\to$ B+B & A+B $\to$ B+B & A+B $\to$ B+B & A+B $\to$ B+B \\
\midrule
Llama   & code & 3.21 $\to$ 1.13 & 13.3 $\to$ 20.0 & 0.74 $\to$ 0.67 & 0.77 $\to$ 0.42 \\
        & math & 8.00 $\to$ 1.12 & 12.8 $\to$ 39.3 & 0.56 $\to$ 0.61 & 0.44 $\to$ 0.61 \\
        & chat & 5.71 $\to$ 1.50 & 3.5 $\to$ 28.8  & 1.05 $\to$ 1.37 & 0.86 $\to$ 0.93 \\
Qwen    & code & 2.17 $\to$ 1.12 & 10.5 $\to$ 14.6 & 3.16 $\to$ 0.58 & 0.32 $\to$ 0.34 \\
        & math & 4.79 $\to$ 1.15 & 13.5 $\to$ 21.1 & 0.65 $\to$ 0.59 & 0.28 $\to$ 0.30 \\
        & chat & 4.65 $\to$ 1.22 & 11.7 $\to$ 20.2 & 0.83 $\to$ 0.86 & 0.48 $\to$ 0.42 \\
SmolLM2 & code & 2.32 $\to$ 1.09 & 7.4 $\to$ 14.3  & 0.57 $\to$ 0.38 & 0.38 $\to$ 0.23 \\
        & math & 4.20 $\to$ 1.09 & 6.6 $\to$ 27.3  & 0.48 $\to$ 0.35 & 0.37 $\to$ 0.31 \\
        & chat & 4.33 $\to$ 1.33 & 3.0 $\to$ 25.2  & 0.53 $\to$ 1.55 & 0.41 $\to$ 0.81 \\
\bottomrule
\end{tabular}
\end{table*}

\noindent Perplexity on natural text can hide failures in tasks that use information from far back in the context~\cite{williams2024impact,jin2025massive}, because most tokens can be predicted from recent context, which stays in FP16.
We therefore add two tests that force the model to read from the quantized part of the cache. If the calibration text mattered mainly for such reading, its effect should grow there.

\subsection{Exact Repetition}
\noindent We split each test segment into a first half A and a second half B.
In the \emph{natural} condition the model reads A and then B, as in the original text.
In the \emph{repeated} condition A is replaced by an exact copy of B, so the model reads B twice.
We measure perplexity only on the second B, so both conditions are scored on the same tokens.
The first copy is fully quantized when the second is read, and the masks are not recalibrated.
In FP16 the copy lowers perplexity from 2.0--7.3 to 1.05--1.35, so the model clearly uses it.
Quantizing with randomly chosen 4-bit channels becomes much more harmful with repetition, for all nine pairs (Table~\ref{tab:repeat}). To use the copy, the model must read it back from the 2-bit cache. The larger penalty from random channel selection suggests that keeping the right channels at 4 bits helps the model use information from the quantized copy.
The gap between in-domain and C4 calibration grows clearly only for SmolLM2 on dialogue (0.53\% $\to$ 1.55\%), more than for the resampled C4 mask (0.41\% $\to$ 0.81\%).
The core-preserving mask keeps 93--100\% of the advantage of the C4 mask.

\subsection{Passkey Retrieval}
\noindent We hide the passkey sentence at five depths (10--90\% of the text) in natural test text, ask for the number at the end and keep the length at 2048 tokens. This gives 465 texts per model.
A text counts as correct if the model ranks every token of the number first.\footnote{We score all answer tokens in one pass with the correct preceding tokens and do not evaluate an end-of-sequence token. Changing later tokens left the scores unchanged. A first validity check showed length-dependent numerical differences and was replaced after the pilot run, before the main results were inspected.}
K2V2 lowers accuracy by 6--30 points. The C4 mask recovers most of this loss.
The random-channel control is worse than the C4 mask for all nine pairs (Figure~\ref{fig:random}b).
In-domain and random-token calibration differ from the C4 mask by a few points, with no consistent sign (Figure~\ref{fig:calib}b).
These small differences are fragile, however.
When we rescored a fixed subset of Qwen texts token by token, 2--11\% of the decisions under quantization changed, and some differences between calibration texts changed by several points.
The disadvantage of random channels remained for all three test domains.

\section{\uppercase{Larger Models}}
\label{sec:large}
\begin{table}[!t]
\caption{The equivalence experiment on the larger models. Each entry counts the model--domain pairs for which the statement holds. Equivalence uses the margin of $\pm0.5\%$ perplexity. Rows without a budget refer to the largest budget, and the random-token row includes three seeds per pair. The Llama-3.1-8B dialogue pair has no K2V2 loss and is counted but not interpreted.}
\label{tab:large}
\centering
\footnotesize
\setlength{\tabcolsep}{2.5pt}
\begin{tabular}{p{0.46\columnwidth}ccc}
\toprule
Statement & Llama & Qwen & 1--1.7B \\
 & 8B & 7B & models \\
\midrule
In-domain $\equiv$ C4, by budget (small to large) & 3, 3, 3 & 2, 1, 2 & 7, 6, 8 \\
Random channels worse than C4 mask & 2/3 & 3/3 & 9/9 \\
Random tokens $\equiv$ C4 (pairs $\times$ seeds) & 9/9 & 0/9 & 17/27 \\
\bottomrule
\end{tabular}
\end{table}

\noindent We repeated the main equivalence experiment on the instruction-tuned Llama-3.1-8B~\cite{llama3} and Qwen2.5-7B~\cite{qwen25}, with the same calibration and test data, budgets, preregistered tests and code.
Both models have a head dimension of 128, so the budgets are 4, 8 and 12 channels per head.
These runs used an NVIDIA A100 GPU. Because bfloat16 results differ slightly between GPUs, we compare models only by relative measures.
We did not repeat the channel-swap experiments or the harder tests.

K2V2 raises perplexity by 6.6\% on code and 8.6\% on mathematics for Llama-3.1-8B, much less than for Llama-3.2-1B. On dialogue it does not raise perplexity at all, so this pair has no loss to recover.
For Qwen2.5-7B the increase is 12--18\%.

On the two informative Llama pairs, in-domain calibration is equivalent to C4 calibration at every budget, and so is random-token calibration (Table~\ref{tab:large}).
Random channels recover only 10--13\% of the K2V2 loss at the largest budget, against 46--60\% for the C4 mask.

Qwen2.5-7B narrows our conclusion in two ways.
First, at the middle budget, the C4 mask is worse than in-domain calibration on mathematics (by 0.93\%) and dialogue (by 0.88\%). This difference does not appear at the smallest or the largest budget, or on code.
Second, random-token calibration is significantly worse than C4 calibration for every pair and seed, by 0.7--1.5\% in perplexity at the largest budget.
On the small models, random tokens were often as good as C4.

The order of the factors is thus the same on all five models. The identity of the channels matters most, and the calibration text matters least.
A calibration text from the target domain was not necessary in most cases. Random tokens, however, were not a reliable substitute for natural calibration text across all models.
Whether the core explanation holds at this scale remains open, since we did not repeat the channel-swap experiments. The Llama results are consistent with it. On Qwen2.5-7B, random tokens may miss part of the high-ranked channels, but we did not measure their overlap with the core.

\section{\uppercase{Related Work}}
\subsection{Mixed-Precision KV Cache Quantization}
\noindent KIVI~\cite{kivi} observed that a few key channels have very large values.
KVQuant~\cite{kvquant} calibrates its quantization ranges offline and reports similar perplexity with WikiText-2 and C4 calibration. Its calibration sets the quantizer's ranges and does not choose which channels are kept at 4 bits.
MixKVQ~\cite{mixkvq} and Kitty~\cite{kitty} select channels online, and Kitty names more robust selection rules as future work.
ChanMix~\cite{chanmix} classifies channels offline from a few WikiText-2 samples and leaves robustness to other data open.
Our prior work~\cite{cetinkaya2027oarskv} proposed a static selection method and observed that its channel ranking transfers between C4 and WikiText-2.
We study how sensitive a static selection is to the calibration text, including large shifts between domains.

\subsection{Calibration Data for Compression}
\noindent For weight quantization and pruning, the source and even the random sample of calibration data can change downstream accuracy, and stable perplexity can hide such changes~\cite{williams2024impact}.
In-domain calibration does not reliably help pruning for the matching task~\cite{bandari2024c4}, and modern models are fairly robust to the calibration set~\cite{paglieri2024outliers}.
When a model generates its own calibration text, uniformly random tokens work worst~\cite{williams2025self}.
These studies concern model weights, not KV cache channels.
Jin et al.\ (2025) show that large values concentrate in a few query and key dimensions of RoPE models and that disrupting them harms the use of context. Our core channels fit this picture, but we do not test whether they are the same dimensions.

\section{\uppercase{Discussion and Limitations}}

\noindent In our experiments, a static mask did not need calibration text from the same domain as the test text.
Web text was as good as in-domain text for most pairs and better for several.
Even random tokens found about 80\% of the core channels.
The high-ranked channels are thus largely shared across the calibration texts we tested.
Our data do not show whether they are determined by the model weights alone, and one simple weight-only rule failed (Section~\ref{sec:swap}).
This may also explain why online and offline selection perform similarly, here and in our prior work~\cite{cetinkaya2027oarskv}. One possible explanation is that both retain similar high-ranked channels and differ mainly near the selection threshold.

The equivalence between in-domain and C4 calibration is not universal.
For Llama on dialogue, in-domain calibration was never better than C4 calibration and sometimes worse.
One Qwen code segment showed large differences between masks that averages hide.

Our study has limitations.
Most experiments use three models with 1--1.7 billion parameters, and the two larger models were tested only for equivalence.
We use simulated quantization, one quantizer and one selection rule, a global top-$K$ over unnormalized scores. A per-layer rule may be more sensitive to the calibration text.
Each model--domain pair has 31 test segments of 2048 tokens, and the retrieval task is synthetic, so we cannot exclude effects in long generations~\cite{alignmentcollapse}.
Equivalence held less often at the smaller budgets.
The random-channel control keeps the per-layer budgets of the C4 mask. It therefore measures the choice of channels within layers, not the per-layer budgets.
We did not measure memory or latency. A static mask removes the per-block scoring of online methods and adds only a fixed list of channel indices, but we did not measure how much time online scoring costs.
Random tokens recover about 80\% of the core channels of the small models, which suggests that these channels depend largely on the model. Whether other data-free scores, for example based on the RoPE frequencies, can find them remains to be tested.
The core explanation rests on channel-swap experiments and correlations. It is consistent with the data but not a complete causal account.

\section{\uppercase{Conclusion}}
\noindent A static choice of 4-bit key channels did not need calibration text from the same domain as the test text in our experiments.
The calibration text changed up to a quarter of the selected channels, but perplexity and passkey accuracy rarely changed, while random channels were clearly worse.
Channel-swap experiments suggest that a core set of high-ranked channels, selected by every calibration text, contributes to this robustness.
On two 7--8B models, in-domain calibration was again rarely needed, but random tokens were not sufficient on one of them.
Generic natural text is therefore a reasonable default for calibrating static channel masks. Checking a few in-domain samples remains advisable, because the equivalence fails in some cases.

\section*{\uppercase{Acknowledgements}}
\begin{itemize}
  \setlength{\itemsep}{0pt}
  \item \textbf{Financial and other Support:} Computing resources used in this work were provided by the National
  Center for High Performance Computing of Turkey (UHeM) under grant number 4029532026.
  \item \textbf{Conflicts of Interest:} The authors have no conflicts of interest to declare.
  \item \textbf{AI Tools:} We used Claude~\cite{claude} in all sections to draft and edit the text, to search the
  literature and to implement the experiment and plotting scripts. We used ChatGPT~\cite{chatgpt} to discuss
  experiment designs and to check the manuscript for consistency. We directed the study, revised all of the text and
  checked every cited work against its original source. We ran all experiments ourselves, generated all figures from
  the recorded results, checked all reported numbers against them and take full responsibility for the content.
\end{itemize}

\bibliographystyle{apalike}
{\small
\bibliography{references_B}}

\end{document}

%% file: figures/schema.tex
% Şematik şekil (Makale B, Şekil 1). main.tex içinde \input{figures/schema.tex} ile çağrılır; tikz gerekir.
% (a) Bir maskenin kalibrasyonla elde edilmesi. (b) Sekiz maskeden çekirdek ve kenar.
% Bütün yazılar >= 7 pt (Springer alt sınırı 6 pt); ölçeklenmeden metin genişliğine (12.2 cm) sığar.
\begin{tikzpicture}[font=\bfseries\scriptsize, >=stealth,
  box/.style={draw, rounded corners=2pt, align=center, inner sep=2pt, text width=1.85cm, minimum height=1.0cm},
  on/.style={fill=black!70}, edge/.style={fill=black!25}, off/.style={fill=white}]
\def\cw{0.15}
% ---------------- (a)
\node[anchor=west] at (-0.05,2.5) {(a) Calibrating a mask};
\node[box] (cal) at (0.95,1.4) {Calibration text\\[1pt]{\mdseries C4, code, math, dialogue or random tokens}};
\node[box] (run) at (3.15,1.4) {Model with\\ 2/4-bit\\ KV cache};
\node[box] (sc) at (5.35,1.4) {Score for each\\ key channel};
\draw[->, thick] (cal) -- (run);
\draw[->, thick] (run) -- (sc);
\draw[->, thick] (sc) -- (7.15,1.4) node[midway, above] {\mdseries top $K$};
% mask grid: 4 layers x 12 key channels; per-layer budgets 4,2,3,1 (K = 10)
\foreach \r/\cols in {0/{1,4,7,10}, 1/{2,9}, 2/{0,5,11}, 3/{6}}{
  \foreach \c in {0,...,11}{\draw[off] (7.25+\c*\cw, 1.85-\r*0.27) rectangle ++(\cw,0.22);}
  \foreach \c in \cols {\draw[on] (7.25+\c*\cw, 1.85-\r*0.27) rectangle ++(\cw,0.22);}
}
\node[anchor=south west] at (7.2,2.12) {Channel mask (dark: 4-bit)};
\foreach \r/\n in {0/4,1/2,2/3,3/1}{\node[anchor=west, inner sep=1pt] at (9.07,1.96-\r*0.27) {\mdseries\n};}
\node[anchor=west, align=left, inner sep=1pt] at (9.35,1.55) {\mdseries per-layer\\[-1pt]\mdseries budget};
\node[anchor=north west, align=left] at (7.2,1.03) {\mdseries rows: layers\\[-1pt]\mdseries columns: key channels};
% ---------------- (b)
\node[anchor=west] at (-0.05,0.2) {(b) Core and edge channels};
\def\bw{0.12}
\foreach \x/\lab/\cols in {0.0/{C4 mask}/{1,4,7,10}, 1.75/{code mask}/{1,2,4,7}, 3.5/{math mask}/{1,4,7,9}}{
  \node[anchor=south] at (\x+0.72,-0.36) {\mdseries \lab};
  \foreach \c in {0,...,11}{\draw[off] (\x+\c*\bw, -0.68) rectangle ++(\bw,0.28);}
  \foreach \c in \cols {\draw[on] (\x+\c*\bw, -0.68) rectangle ++(\bw,0.28);}
}
\node[anchor=south] at (5.75,-0.36) {\mdseries 8 masks};
\node at (5.75,-0.54) {$\cdots$};
\draw[->, thick] (6.35,-0.54) -- (7.15,-0.54);
\foreach \c in {0,...,11}{\draw[off] (7.25+\c*\cw, -0.68) rectangle ++(\cw,0.28);}
\foreach \c in {1,4,7}{\draw[on] (7.25+\c*\cw, -0.68) rectangle ++(\cw,0.28);}
\draw[edge] (7.25+10*\cw, -0.68) rectangle ++(\cw,0.28);
\node[anchor=south] at (8.15,-0.36) {\mdseries C4 mask, split};
\draw[on] (9.25,-0.34) rectangle ++(0.16,0.13); \node[anchor=west, inner sep=1pt] at (9.45,-0.275) {\mdseries core: in all 8};
\draw[edge] (9.25,-0.69) rectangle ++(0.16,0.13); \node[anchor=west, inner sep=1pt] at (9.45,-0.625) {\mdseries edge: rest};
\end{tikzpicture}